\documentclass[10pt,twocolumn,letterpaper]{article}
\usepackage{preprint}
\usepackage{times}
\usepackage{graphicx}
\usepackage{amsmath,amssymb}
\usepackage{booktabs,multirow,makecell}
\usepackage{placeins}
\usepackage[numbers,sort&compress]{natbib}
\usepackage[accsupp]{axessibility}
\usepackage{xcolor}
\usepackage{array}
\newcommand{\method}{LG-MVSNet}
\newcommand{\lgdtname}{Local Geometry-Guided Distribution Transport}
\newcommand{\lgdt}{LGDT}
\newcommand{\gcfename}{Geometry-Conditioned Feature Enhancement}
\newcommand{\gcfe}{GCFE}
\newcommand{\cggname}{Cross-View Geometric Guidance}
\newcommand{\cgg}{CGG}
\newcommand{\yes}{\ensuremath{\checkmark}}
\newcommand{\no}{\ensuremath{\text{--}}}

\definecolor{linkblue}{rgb}{0.21,0.49,0.74}
\usepackage[pagebackref,breaklinks,colorlinks,allcolors=linkblue]{hyperref}
\usepackage[capitalize]{cleveref}
\AtEndPreamble{%
  \crefname{section}{Sec.}{Secs.}
  \Crefname{section}{Sec.}{Secs.}
  \crefname{table}{Tab.}{Tabs.}
  \Crefname{table}{Tab.}{Tabs.}
  \crefname{figure}{Fig.}{Figs.}
  \Crefname{figure}{Fig.}{Figs.}
}
\definecolor{firstplace}{RGB}{255,179,179}   %
\definecolor{secondplace}{RGB}{255,217,179} %
\definecolor{thirdplace}{RGB}{255,255,180}   %
\title{\method{}: Local Geometry-Guided\\
Distribution Transport for Multi-View Stereo}
\author{%
  Kaiqiang Xiong\textsuperscript{1}
  \quad Zhaosheng Wang\textsuperscript{1}
  \quad Wei Shan\textsuperscript{1}
  \quad Huachen Gao\textsuperscript{2}
  \quad Maoqing Yao\textsuperscript{1} \\[4pt]
  {\normalsize\textsuperscript{1}AgiBot Genie,\quad
    \textsuperscript{2}Westlake University} \\[2pt]
  {\ttfamily\small xiongkaiqiang@abigot.com} \\
  {\small\url{https://genie-universal-algorithm.github.io/LG-MVSNet/}}%
}
\date{}
\hypersetup{pdfauthor={Kaiqiang Xiong, Zhaosheng Wang, Wei Shan, Huachen Gao, Maoqing Yao}}

\hypersetup{pdftitle={LG-MVSNet: Local Geometry-Guided Distribution Transport for Multi-View Stereo},
  pdfsubject={Multi-view stereo}, pdfkeywords={Multi-view stereo, depth estimation, local geometry, probability transport}}
\begin{document}
\maketitle
\begin{abstract}
Multi-view stereo (MVS) produces ambiguous depth distributions in weakly textured and view-dependent regions, even when nearby pixels provide informative matches.
Local monocular geometry can connect these observations, but neighboring distributions have different depth candidates and interval widths.
We present {\bf{\method{}}}, which turns local monocular geometry into mappings for transporting multi-view matching probability mass.
Its core, \lgdtname{} (\lgdt), learns neighboring hypothesis correspondences from scale-invariant monocular structure and matching confidence.
It divides neighboring probability mass among overlapping target intervals, with support-aware weights and a learned gate controlling the imported evidence.
Two supporting modules strengthen the matching evidence: \gcfename{} (\gcfe) injects local monocular and viewing geometry into features, and \cggname{} (\cgg) guides source aggregation with corresponding 3D hypotheses and source depth distributions.
With monocular inputs and both supporting modules fixed, \lgdt{} reduces DTU Overall error from 0.277 to 0.270\,mm.
The complete method achieves the lowest DTU Overall error and the highest mean Tanks\&Temples F-score among the compared methods, with 69.47 and 45.03 on the Intermediate and Advanced sets.
\end{abstract}

\begin{figure}[t]
  \centering
  \includegraphics[width=0.98\linewidth]{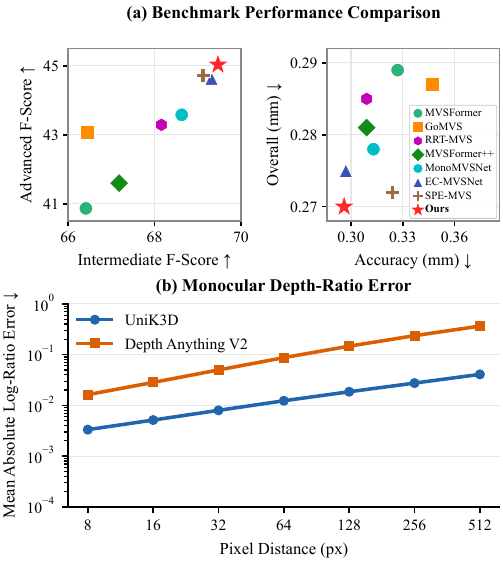}
  \caption{\textbf{Benchmark performance and monocular depth-ratio error.} (a) Tanks\&Temples Intermediate/Advanced F-score and DTU accuracy/Overall error. (b) Mean absolute log-depth-ratio error for UniK3D~\cite{piccinelli2025unik3d} and Depth Anything V2~\cite{DA2} on identical pixel pairs from 22 DTU test scans (1,078 views). All shared valid pixels are included, with no confidence selection or GT alignment. Axes are logarithmic; distances are in input pixels on the $1/8$ grid. Views are averaged within scans, and scans are weighted equally.}
  \label{fig:overview_results}
\end{figure}
\section{Introduction}
\label{sec:intro}
Multi-view stereo (MVS) recovers dense 3D geometry from calibrated images and supports robotics, autonomous driving, and virtual and augmented reality (VR/AR)~\cite{seitz2006comparison,furukawa2009accurate}.
Traditional methods establish dense correspondences with hand-crafted matching costs~\cite{furukawa2009accurate,schonberger2016pixelwise}, while recent learning-based approaches build cost volumes by matching multi-view features over depth hypotheses and regularize them into depth probability distributions~\cite{yao2018mvsnet,gu2020cascade,cao2024mvsformerpp}.

Reliable matching remains difficult where texture is weak or appearance is specular.
Recent methods exploit surface cues from monocular depth models, which infer structure from learned shape priors without relying on image correspondences.
MonoMVSNet~\cite{monomvs2025} combines monocular features, scale-aligned depth candidates, and relative-depth supervision, while EC-MVSNet~\cite{wang2026ecmvsnet} uses monocular features for depth refinement and propagation.
These methods improve benchmark performance (\cref{fig:overview_results}(a)), but matching evidence can remain ambiguous in challenging regions.

Local monocular geometry offers a way to connect ambiguous predictions with informative neighboring matches.
On a shared surface, one pixel may have a sharply peaked matching distribution while another spreads probability across several hypotheses.
Surface depth varies across pixels, and cascade refinement assigns each pixel different candidate locations and interval widths.
Sharing their evidence requires both geometric correspondence and probability allocation: a neighbor's depth bin can map across several target bins.
We propose \method{}, which converts scale-invariant local monocular structure into hypothesis correspondences for transporting metric matching evidence.

\lgdtname{} (\lgdt) learns these correspondences from monocular structure and matching confidence.
After cost-volume regularization, it divides neighboring probability mass among the mapped target intervals.
Neighbor weights select the contributing observations, and a target gate controls their combined influence on the original matching distribution.
Local geometry specifies where probability should move, while matching supplies its metric support.

To strengthen the evidence used in this propagation, we further introduce \gcfename{} (\gcfe) and \cggname{} (\cgg).
\gcfe{} conditions neighborhood feature interaction and fusion on local monocular structure and viewing geometry.
\cgg{} exchanges coarse cost-volume features at corresponding 3D hypotheses and uses source-view depth distributions to guide candidate-specific aggregation through support, occlusion, and free-space cues.

\begingroup
\clubpenalty=10000
\widowpenalty=10000
Our contributions are summarized as follows:
\nopagebreak[4]
\begin{itemize}
  \item We propose \lgdt{}, which converts local monocular geometry into learned hypothesis mappings and transports regularized matching probability mass across different candidate grids by interval integration.
  \item We introduce two supporting modules, \gcfe{} and \cgg{}, which inject local monocular, viewing, and cross-view geometry into multi-view matching to strengthen the evidence used by \lgdt{}.
  \item Controlled module, operator, and prior ablations demonstrate the benefit of \lgdt{}. The full method achieves the lowest Overall error on DTU~\cite{aanaes2016large} and the highest mean F-score on both Tanks\&Temples~\cite{knapitsch2017tanks} sets among the compared methods.
\end{itemize}
\endgroup

\section{Related Work}
\label{sec:rel}
\begin{figure*}[t]
  \centering
  \includegraphics[width=\linewidth]{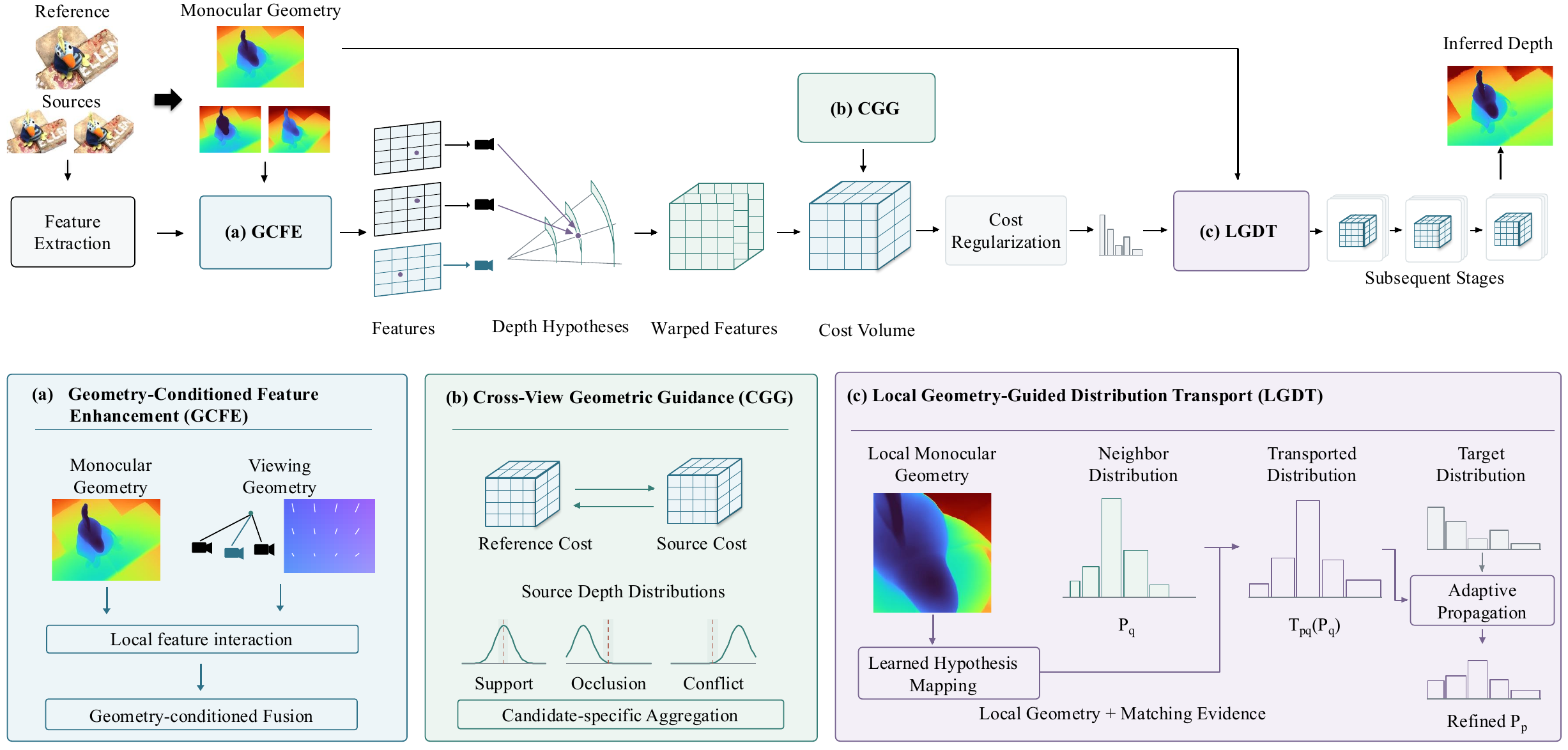}
  \caption{Overview of \method{}. The core module, \lgdtname{} (\lgdt, purple), learns a local depth mapping and integrates neighboring probability mass over target intervals. Two supporting modules strengthen its matching evidence: \gcfename{} (\gcfe, blue) enhances matching features with local monocular and viewing geometry, and \cggname{} (\cgg, green) combines hypothesis-aligned cost exchange with source-distribution guidance. Gray blocks show the inherited matching backbone.}
  \label{fig:framework}
\end{figure*}
\paragraph{Learning-based Multi-View Stereo (MVS).}
Early networks reconstruct voxel grids~\cite{ji2017surfacenet,kar2017learning}, while MVSNet~\cite{yao2018mvsnet} estimates depth from a reference-view cost volume.
Recurrent regularization~\cite{yao2019recurrent,wei2021aa}, cascades~\cite{gu2020cascade,yang2020cost}, and adaptive candidates~\cite{cheng2020ucsnet,wang2021patchmatchnet} improve efficiency.
Depth inference also uses iterative probability estimation~\cite{wang2022itermvs}, dynamic cost volumes~\cite{wang2022efficient}, inverse-depth regression~\cite{xu2020learning}, importance sampling~\cite{wang2022mvsnet}, and binary search~\cite{mi2022generalized}.
Patch-wise confidence aggregation~\cite{luo2019p}, transformers~\cite{ding2022transmvsnet,wang2022mvster,jiang2025rrtmvs}, and state-space models~\cite{jiang2025mvsmamba} strengthen matching.
MVSFormer~\cite{cao2022mvsformer} and MVSFormer++~\cite{cao2024mvsformerpp} combine CNN features with pretrained transformers.

\paragraph{Monocular priors for MVS.}
Monocular priors supply shape cues where multi-view matching is ambiguous.
Bae et al.~\cite{bae2022multi} fuse single-view depth probabilities with multi-view geometry, and MonoMVSNet~\cite{monomvs2025} combines monocular features, scale-aligned depth candidates, and relative-depth supervision.
SPE-MVS~\cite{wang2026spemvs} uses monocular depth for spatial encoding and matching costs, while EC-MVSNet~\cite{wang2026ecmvsnet} uses monocular features to refine depth distributions.
\method{} uses monocular geometry to define correspondences between neighboring depth distributions.
The transferred probabilities come from multi-view matching, and local structure determines their placement on the target candidate grid.

\paragraph{Feed-forward 3D geometry.}
DUSt3R~\cite{wang2024dust3r} predicts point maps from image pairs, MASt3R~\cite{leroy2024mast3r} adds 3D-grounded matching descriptors, and VGGT~\cite{wang2025vggt} jointly predicts cameras, depth, point maps, and tracks.
$\pi^3$~\cite{wang2025pi} predicts cameras and local point maps with a permutation-equivariant architecture, while Depth Anything 3~\cite{depthanything3} predicts consistent geometry from arbitrary views with optional camera poses.
These models directly predict geometry with inferred or optional camera information.
Our calibrated MVS setting assumes known intrinsics and extrinsics and uses them to construct metric matching distributions, whose competing hypotheses are retained during refinement.

\paragraph{Geometry-guided evidence aggregation.}
Geometry-guided aggregation uses spatial and surface relations to organize matching evidence.
Epipolar transformers~\cite{liu2023epinonlocal,liao2022wtmvsnet} restrict interaction to geometrically related image regions, and visibility-aware aggregation~\cite{xu2020pvsnet,zhang2020visibility} weights source observations.
PatchMatchNet~\cite{wang2021patchmatchnet} propagates depth hypotheses from learned neighboring offsets.
GeoMVSNet~\cite{zhang2023geomvsnet} embeds coarse depth into structural features and coarse probability volumes into finer-stage regularization.
GoMVS~\cite{gomvs2024} derives neighboring depth mappings from surface normals under a local plane assumption and interpolates matching cost features for convolutional aggregation.
This correspondence depends on normal accuracy and the shared-plane approximation, which curvature or boundary-crossing neighbors can violate.
\lgdt{} learns pairwise correspondences from scale-invariant monocular depth ratios and matching confidence, without enforcing a shared plane or estimating normals.
It operates on regularized probability mass: even with an exact correspondence, a mapped bin can overlap several target bins.
Interval integration accounts for that split and records the mass retained inside the target search range.
The fixed-ratio and point-sampling controls in \cref{tab:lgdt_operators} isolate mapping adaptation and probability allocation within our framework.

\section{Method}
\label{sec:method}
\begin{figure*}[t]
  \centering
  \includegraphics[width=0.98\linewidth]{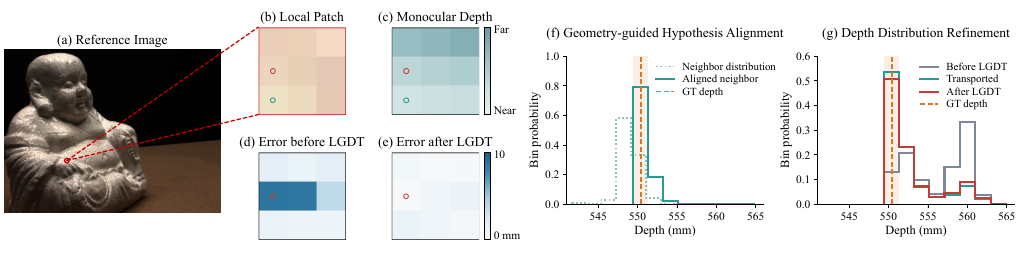}
  \caption{\textbf{Local geometry-guided distribution transport.} The reference image, local patch, and monocular depth appear in (a--c). A learned geometric mapping aligns a neighboring distribution with target depth intervals in (f). Integrating probability over these intervals gives the transported distribution used for refinement in (g). Panels (d,e) show depth errors before and after the update.}
  \label{fig:lgdt_mechanism}
\end{figure*}

\subsection{Overview}
\label{sec:overview}
\label{sec:nativeray}

Given a reference image $I_0$ and $K$ calibrated source images $\{I_s\}_{s=1}^K$, \method{} estimates a dense reference depth map.
The MVSFormer++~\cite{cao2024mvsformerpp} backbone matches CNN and frozen DINOv2~\cite{oquab2023dinov2} features over depth hypotheses and regularizes the cost volume into a softmax depth distribution.
\lgdt{} refines this distribution at each stage, while \gcfe{} and \cgg{} strengthen its features and cost volumes (\cref{fig:framework}).
Each refined estimate centers the next stage's narrower candidate range.

We sweep distance $d$ along calibrated unit rays $\mathbf r_{i,p}$, matching UniK3D's radial depth convention.
Camera-Z depth is $z=d\,r_z$; below, \emph{depth} refers to $d$.

\subsection{Local Monocular Geometry}
\label{sec:features}
For each view, a frozen UniK3D model~\cite{piccinelli2025unik3d} conditioned on known viewing directions predicts a depth map $\tilde d_i$ and an error map.
We retain finite positive depths among the 70\% of pixels with lowest predicted error, selected independently per view without GT.
The mask selects prior relations; all GT-valid pixels remain supervised and evaluated.
Prior reliability and matching confidence measure different quantities: weak multi-view evidence does not by itself invalidate a monocular relation.
For neighboring retained pixels $p,q$ in the same view, we encode
\begin{equation}
 \Delta_{pq}=\log\tilde d_p-\log\tilde d_q,\qquad
 \mathbf v_{pq}=\frac{\tilde d_q\mathbf r_q-\tilde d_p\mathbf r_p}
 {\tfrac12(\tilde d_p+\tilde d_q)}.
 \label{eq:relations}
\end{equation}
Both terms are invariant to positive monocular depth scaling.
Together with ray angle, predicted errors, and validity, they form the relation code $\mathcal R_{pq}$ used by \lgdt{} and \gcfe{}.
The trainable CNN also receives mean-subtracted monocular log-depth as an input channel.

\begingroup
\hyphenpenalty=10000
\spaceskip=1pt\relax
\subsection{\lgdtname{}}
\label{sec:posterior}
\endgroup

A weakly textured or specular pixel may have ambiguous matches while its neighbor has a sharply peaked distribution.
\lgdt{} aligns their hypotheses using local monocular structure and matching confidence, then transfers the neighbor's probability mass to target intervals (\cref{fig:lgdt_mechanism}).

\paragraph{Geometry-guided hypothesis mapping.}
For each of the four adjacent neighbors $q$ of a target pixel $p$, a small network takes $\mathcal R_{pq}$, both pixels' matching confidence (normalized entropy, peak probability, top-two gap), the disagreement between matching and monocular depth ratios, and available cross-view support.
These inputs are detached.
The network predicts a neighbor score $s_{pq}$ and a coefficient $\beta_{pq}\in(0,1.5)$ defining
\begin{equation}
 \alpha_{pq}=\exp(\beta_{pq}\Delta_{pq}),\qquad
 d_p=\alpha_{pq}d_q.
 \label{eq:posteriorratio}
\end{equation}
$\beta_{pq}=1$ applies the monocular ratio directly.
Values below one move the mapping toward identity; values above one increase its depth variation.
The coefficient adjusts the magnitude of the monocular log-ratio while preserving its sign.

\paragraph{Probability transfer into target intervals.}
Neighboring pixels have different candidate grids, so a mapped bin can straddle several target intervals.
Each neighbor candidate's mass is uniform over its classification interval, bounded by candidate midpoints.
This defines a piecewise-linear CDF $F_q$, clamped to zero and one outside its support.
For a target interval $[b_{p,k},b_{p,k+1}]$, the transported mass is
\begin{equation}
 m_{pq,k}=F_q(b_{p,k+1}/\alpha_{pq})-F_q(b_{p,k}/\alpha_{pq}).
 \label{eq:transport}
\end{equation}
This is the integral of the mapped piecewise-constant density over each target bin, accounting for its location and width under non-uniform spacing.
A center query can miss mass when a mapped source bin crosses a target boundary; integration allocates it to every overlapping bin.
CDF queries use memory linear in the candidate count.

\paragraph{Adaptive distribution refinement.}
The mapped distribution may fall partly outside the target search range.
We measure the retained mass $o_{pq}=\sum_k m_{pq,k}$ and discard messages with $o_{pq}<0.05$ or invalid monocular geometry.
Dividing by $o_{pq}$ gives the distribution conditional on the retained support.
Neighbor weights $w_{pq}$ are a masked softmax over $s_{pq}+\log o_{pq}$, so partial overlap reduces a message's weight before normalization.
A gate $\eta_p\in[0,1]$, predicted from target confidence, monocular error, cross-view support, and the fraction of valid neighbors, controls
\begin{equation}
 P_p^{\rm final}=(1-\eta_p)P_p^{\rm raw}
 +\eta_p\sum_{q\in\mathcal N_4(p)}w_{pq}\frac{m_{pq}}{o_{pq}},
 \label{eq:finalposterior}
\end{equation}
with $\eta_p=0$ when no valid message exists, preserving the raw prediction exactly.
The weights select among neighbors, while $\eta_p$ controls their total contribution, including when only one message is accepted.
The convex mixture stays normalized and retains the raw distribution with weight $1-\eta_p$.

\paragraph{Metric evidence and spatial reach.}
A neighboring peak near $d_q$ contributes probability near target depth $\alpha_{pq}d_q$.
Multi-view matching supplies its metric support, and local geometry determines its placement.
Each stage applies one four-neighbor update.
At $1/8$ resolution, this step spans eight input pixels; the refined estimate centers the next stage's candidate range, carrying coarse evidence into subsequent refinement.

\subsection{Geometry-Aware Matching Evidence}
\label{sec:coarse}
\paragraph{\gcfename{}.}
\gcfe{} injects local surface structure and viewing geometry into matching features. At the coarsest level, a small network scores the eight neighbors of each pixel from $\mathcal R_{pq}$, appearance differences, viewing directions, and relative camera centers, and a masked softmax gives weights $\omega_{pq}$ for
\begin{equation}
 \mathbf f'_p=\mathbf f_p+
 W\sum_{q\in\mathcal N_8(p)}\omega_{pq}(\mathbf f_q-\mathbf f_p),
 \label{eq:featureupdate}
\end{equation}
where $W$ is a pointwise projection.
A channel-wise gate $\mathbf g_p\in[-1,1]$ then scales the added DINOv2 features by $1+0.5\mathbf g_p$.

\paragraph{\cggname{}.}
\cgg{} uses source depth distributions to distinguish support, possible occlusion, and free-space conflict.
We build a coarse cost volume per view with a shared lightweight regularizer; each source uses the reference and at most one nearby view.
Before regularization, the volumes exchange bounded messages at corresponding 3D hypotheses $\mathbf X_{i,p}(d)=\mathbf c_i+dR_i\mathbf r_{i,p}$.
We project each hypothesis to the other view and interpolate its cost volume at the projected pixel and inverse-depth coordinate.
The resulting source distributions guide the reference at stage 2.
For a reference hypothesis at source distance $d_s$ with source CDF $F_s$ and tolerance $\tau$, we query
\begin{equation}
 \begin{split}
 &e_{\rm near}=F_s(d_s-\tau),\quad
 e_{\rm far}=1-F_s(d_s+\tau),\\
 &e_{\rm same}=1-e_{\rm near}-e_{\rm far},
 \end{split}
 \label{eq:evidence}
\end{equation}
Here, $e_{\rm near}$ indicates possible occlusion, $e_{\rm same}$ support, and $e_{\rm far}$ free-space conflict.
A small network maps these cues and the source matching quality $q_s$ to $a_s,b_s$, giving a source weight multiplier $\exp(2q_s\tanh a_s)$ and a bounded logit correction $-0.5\,q_s e_{\rm far}\tanh b_s$.
Source queries are detached, and each source distribution is supervised by its own ground truth.

\subsection{Training and Inference}
\label{sec:supervision}
We train the backbone and all modules jointly with UniK3D and DINOv2 frozen. Ground truth is converted to ray distance, $d^*=z^*/r_z$, and cross-entropy over candidate intervals supervises valid pixels.
With $\mathcal L^{(\cdot)}$ summing equally weighted reference stages and the source coarse branches, we supervise the final distributions and, as an auxiliary term, the raw distributions before \lgdt{}:
\begin{equation}
 \begin{split}
 \mathcal L&=\mathcal L^{\rm final}+\lambda_r\mathcal L^{\rm raw},\\
 \mathcal L^{(\cdot)}&=\sum_{\ell=1}^4\mathcal L_{\rm CE}(P_0^{\ell},d_0^*)
 +\frac{\lambda_s}{K}\sum_{s=1}^K\mathcal L_{\rm CE}(P_s^1,d_s^*),
 \end{split}
 \label{eq:losstotal}
\end{equation}
with $(\lambda_s,\lambda_r)=(0.5,0.1)$.
The final-distribution loss jointly trains the mapping, neighbor weights, and gate of \lgdt{}; the raw-distribution term maintains direct supervision of multi-view matching.
Candidates are uniform in inverse depth, starting from the camera range and recentered on the preceding estimate at finer stages.
At inference we output the temperature-weighted MVSFormer~\cite{cao2022mvsformer} depth in camera-Z for evaluation and fusion.

\section{Experiments}
\label{sec:exp}

\subsection{Datasets and Implementation}
We train on 97 scans of DTU~\cite{aanaes2016large} with five images per sample and follow the DTU validation split of MVSFormer++~\cite{cao2024mvsformerpp}.
We evaluate reconstruction on DTU and the Intermediate and Advanced sets of Tanks\&Temples~\cite{knapitsch2017tanks}.

The reference cascade has four resolutions, $1/8,1/4,1/2,1$, with 32/16/8/4 candidates; source branches run at the coarsest level with 16 candidates and at most two support views. DINOv2 and the UniK3D ViT-B prior are frozen, and known viewing directions condition offline monocular prediction for every view. \lgdt{} runs at all reference stages and each source coarse branch, with gate networks on a stride-4 grid resized to each stage; \gcfe{} runs at the coarsest feature level, and source-distribution guidance in \cgg{} runs at reference stage 2.

Training uses 16 epochs, global batch size 16, and eight GPUs, with AdamW at learning rate $10^{-3}$, zero weight decay, and cosine decay after 500 warmup steps. Image sizes follow MVSFormer++~\cite{cao2024mvsformerpp}. Our reconstruction results are averaged over three training runs.

\subsection{Benchmark Results on DTU}
\begin{figure*}[t]
  \centering
  \includegraphics[width=0.97\linewidth]{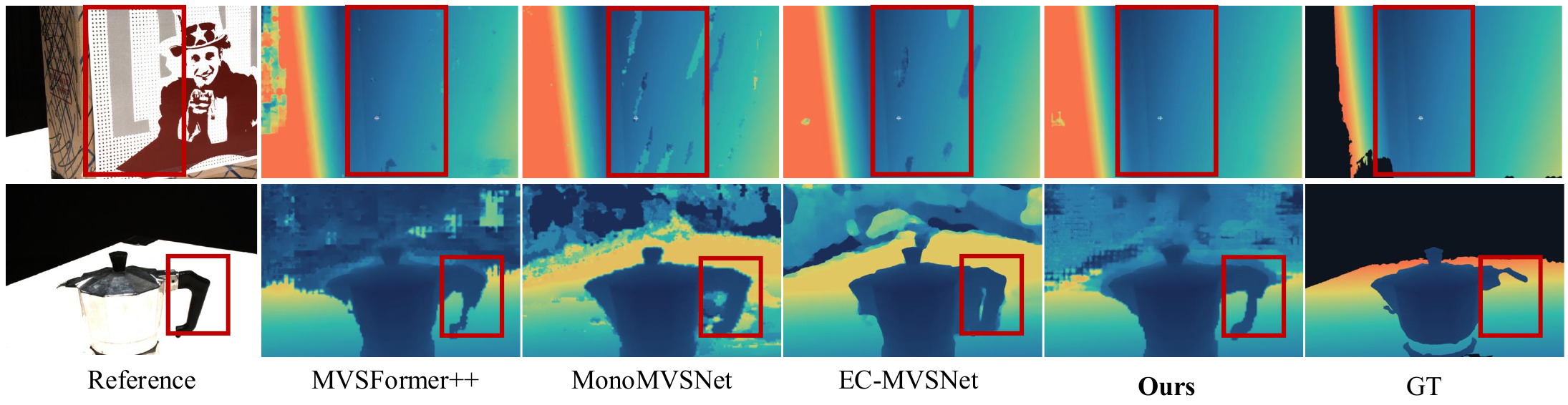}
  \caption{\textbf{Depth prediction comparison on DTU~\cite{aanaes2016large}.} \method{} recovers more complete surfaces in weakly textured regions and preserves the highlighted thin structures.}
  \label{fig:teaser}
\end{figure*}
\begin{table}[t]
\centering
\caption{{\bf Quantitative results on DTU evaluation set} (mm). Competitor results are quoted from the original papers.}
\label{tab:dtu}
\small
\setlength{\tabcolsep}{2.5pt}
\begin{tabular}{lccc}
\toprule
Method & Acc.$\downarrow$ & Comp.$\downarrow$ & Overall$\downarrow$\\
\midrule

CasMVSNet~\cite{gu2020cascade} & 0.325 & 0.385 & 0.355\\
UniMVSNet~\cite{peng2022rethinking} & 0.352 & 0.278 & 0.315\\
MVSTER~\cite{wang2022mvster} & 0.350 & 0.276 & 0.313\\
TransMVSNet~\cite{ding2022transmvsnet} & 0.321 & 0.289 & 0.305\\
WT-MVSNet~\cite{liao2022wtmvsnet}   &  \colorbox{thirdplace}{0.309} &  0.281 &  0.295\\
GeoMVSNet~\cite{zhang2023geomvsnet} & 0.331 & 0.259 & 0.295\\
MVSFormer~\cite{cao2022mvsformer} & 0.327 & 0.251 & 0.289\\
GoMVS~\cite{gomvs2024} & 0.347 & \colorbox{secondplace}{0.227} & 0.287\\
RRT-MVS~\cite{jiang2025rrtmvs} & \colorbox{thirdplace}{0.309} & 0.261 & 0.285\\
MVSFormer++~\cite{cao2024mvsformerpp} & \colorbox{thirdplace}{0.309} & 0.252 & 0.281\\
MonoMVSNet~\cite{monomvs2025} & 0.313 & \colorbox{thirdplace}{0.243} & 0.278\\
EC-MVSNet~\cite{wang2026ecmvsnet} & \colorbox{secondplace}{0.297} & 0.253 & \colorbox{thirdplace}{0.275}\\
SPE-MVS~\cite{wang2026spemvs} & 0.324 & \colorbox{firstplace}{0.220} & \colorbox{secondplace}{0.272}\\
\midrule
\bf{\method{} (Ours)} & \colorbox{firstplace}{0.296} & 0.244 & \colorbox{firstplace}{0.270}\\
\bottomrule
\end{tabular}
\end{table}

DTU inference uses five views at $1152\times1536$ and exports camera-Z depth. Point clouds are fused with the same configuration as the baseline. The official MATLAB evaluation reports accuracy, completeness, and Overall.

In \cref{tab:dtu}, \method{} achieves the lowest accuracy and Overall errors, at 0.296 and 0.270\,mm, with completeness at 0.244\,mm. Relative to MVSFormer++, accuracy and Overall improve by 4.2\% and 3.9\%.

\begin{figure*}[t]
\centering
\includegraphics[width=0.97\linewidth]{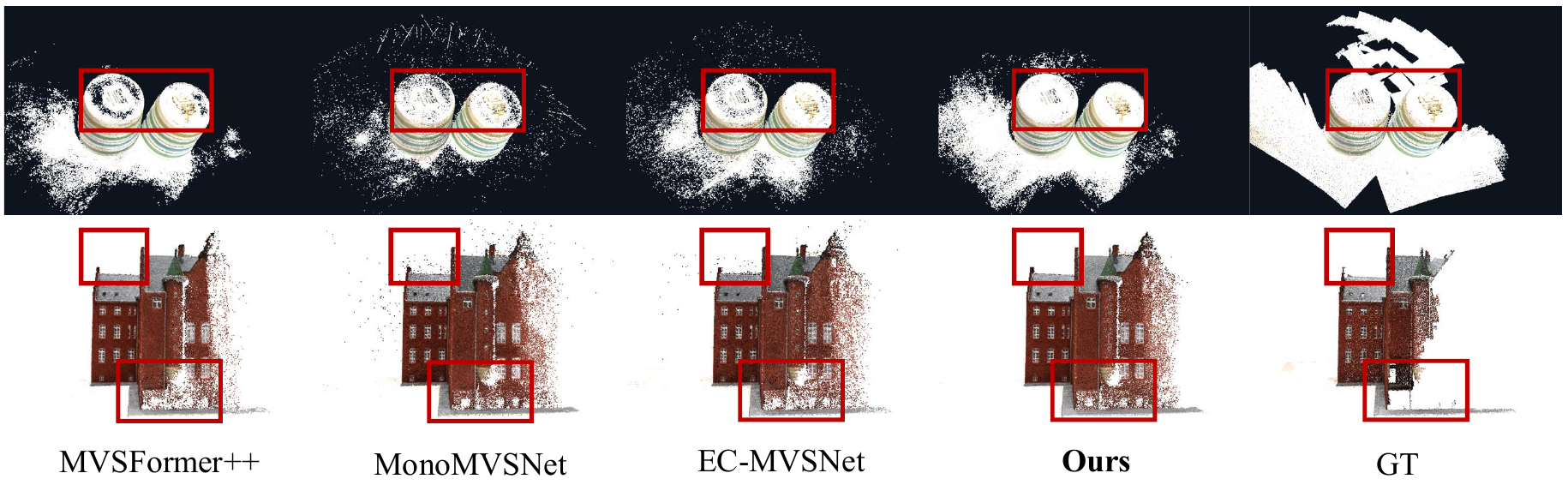}
\caption{\textbf{Point-cloud comparison on DTU~\cite{aanaes2016large}.} \method{} improves surface coverage and reduces scattered points in the highlighted weakly textured regions or near object boundaries.}
\label{fig:dtu_pc}
\end{figure*}

Compared with MVSFormer++, MonoMVSNet, and EC-MVSNet, \method{} recovers more complete weakly textured surfaces and better preserves the highlighted thin structures and boundaries (\cref{fig:teaser}).
\Cref{fig:dtu_pc} shows improved point-cloud coverage with fewer scattered points.

\subsection{Benchmark Results on Tanks\&Temples}
\label{sec:tanks_protocol}
\begin{table*}[t]
\centering
\caption{{\bf Quantitative results of F-score on Tanks\&Temples benchmark.} Competitor results are quoted from the original papers.}
\label{tab:tanks}
\setlength{\tabcolsep}{2.5pt}
\setlength{\fboxsep}{1pt}
\scriptsize
\begin{tabular}{l*{16}{c}}
\toprule
&\multicolumn{9}{c}{Intermediate$\uparrow$}&\multicolumn{7}{c}{Advanced$\uparrow$}\\
\cmidrule(lr){2-10}\cmidrule(lr){11-17}
Method                                          & Mean  & Fam.  & Fra.  & Horse & Light. & M60   & Pan.  & Play.  & Train  & Mean       & Aud.      & Ball.     & Court. & Mus.   & Pal.   & Temp.\\
\midrule
CasMVSNet~\cite{gu2020cascade} & 56.84 & 76.37 & 58.45 & 46.26 & 55.81 & 56.11 & 54.06 & 58.18 & 49.51 & 31.12 & 19.81 & 38.46 & 29.10 & 43.87 & 27.36 & 28.11 \\
UniMVSNet~\cite{peng2022rethinking} & 64.36 & 81.20 & 66.43 & 53.11 & 63.46 & 66.09 & 64.84 & 62.23 & 57.53 & 38.96 & 28.33 & 44.36 & 39.74 & 52.89 & 33.80 & 34.63 \\
TransMVSNet~\cite{ding2022transmvsnet} & 63.52 & 80.92 & 65.83 & 56.94 & 62.54 & 63.06 & 60.00 & 60.20 & 58.67 & 37.00 & 24.84 & 44.59 & 34.77 & 46.49 & 34.69 & 36.62 \\
MVSTER~\cite{wang2022mvster} & 60.92 & 80.21 & 63.51 & 52.30 & 61.38 & 61.47 & 58.16 & 58.98 & 51.38 & 37.53 & 26.68 & 42.14 & 35.65 & 49.37 & 32.16 & 39.19 \\
WT-MVSNet~\cite{liao2022wtmvsnet} & 65.34 & 81.87 & 67.33 & 57.76 & 64.77 & 65.68 & 64.61 & 62.35 & 58.38 & 39.91 & 29.20 & 44.48 & 39.55 & 53.49 & 34.57 & 38.15 \\
GeoMVSNet~\cite{zhang2023geomvsnet} & 65.89 & 81.64 & 67.53 & 55.78 & 68.02 & 65.49 & 67.19 & 63.27 & 58.22 & 41.52 & 30.23 & 46.54 & 39.98 & 53.05 & 35.98 & 43.34 \\
MVSFormer~\cite{cao2022mvsformer} & 66.41 & 82.06 & 69.33 & 60.59 & 68.54 & 65.67 & 64.07 & 61.45 & 59.54 & 40.87 & 28.22 & 46.75 & 39.30 & 52.88 & 35.16 & 42.95 \\
GoMVS~\cite{gomvs2024} & 66.44 & \colorbox{thirdplace}{82.68} & 69.23 & \colorbox{firstplace}{69.19} & 63.56 & 65.13 & 62.10 & 58.81 & 60.80 & 43.07 & \colorbox{firstplace}{35.52} & 47.15 & \colorbox{secondplace}{42.52} & 52.08 & 36.34 & 44.82 \\
MVSFormer++~\cite{cao2024mvsformerpp} & 67.18 & \colorbox{secondplace}{82.69} & 69.44 & 64.24 & 69.16 & 64.13 & 66.43 & 61.19 & 60.12 & 41.60 & 29.93 & 45.69 & 39.46 & 53.58 & 35.56 & 45.39 \\
RRT-MVS~\cite{jiang2025rrtmvs} & 68.16 & 82.54 & 72.31 & 61.44 & 69.89 & 65.32 & \colorbox{thirdplace}{68.88} & 64.45 & 60.48 & 43.29 & 30.95 & 46.42 & 41.13 & 55.46 & \colorbox{secondplace}{37.63} & 48.12 \\
MonoMVSNet~\cite{monomvs2025} & 68.63 & 82.38 & 72.89 & 62.80 & \colorbox{firstplace}{70.49} & 65.79 & 68.54 & 65.54 & 60.59 & 43.58 & 30.33 & 46.76 & \colorbox{firstplace}{42.90} & \colorbox{firstplace}{56.31} & 37.28 & 47.88 \\
SPE-MVS~\cite{wang2026spemvs} & \colorbox{thirdplace}{69.13} & \colorbox{firstplace}{82.85} & \colorbox{firstplace}{73.56} & 64.51 & \colorbox{secondplace}{70.33} & \colorbox{firstplace}{67.35} & 65.87 & \colorbox{firstplace}{66.14} & \colorbox{firstplace}{62.41} & \colorbox{secondplace}{44.72} & 32.45 & \colorbox{secondplace}{49.96} & 41.75 & \colorbox{thirdplace}{56.05} & 37.23 & \colorbox{secondplace}{50.89} \\
EC-MVSNet~\cite{wang2026ecmvsnet} & \colorbox{secondplace}{69.32} & 82.19 & \colorbox{secondplace}{73.20} & \colorbox{thirdplace}{65.55} & \colorbox{thirdplace}{69.98} & \colorbox{thirdplace}{66.44} & \colorbox{secondplace}{68.99} & \colorbox{secondplace}{66.10} & \colorbox{secondplace}{62.07} & \colorbox{thirdplace}{44.63} & \colorbox{secondplace}{33.30} & \colorbox{thirdplace}{49.28} & 41.02 & 55.90 & \colorbox{thirdplace}{37.39} & \colorbox{secondplace}{50.89} \\

\midrule
\bf{\method{} (Ours)} & \colorbox{firstplace}{69.47} & 82.59 & \colorbox{thirdplace}{73.01} & \colorbox{secondplace}{65.61} & 69.57 & \colorbox{secondplace}{66.57} & \colorbox{firstplace}{70.80} & \colorbox{thirdplace}{65.70} & \colorbox{thirdplace}{61.94} & \colorbox{firstplace}{45.03} & \colorbox{thirdplace}{33.12} & \colorbox{firstplace}{50.37} & \colorbox{thirdplace}{41.99} & \colorbox{secondplace}{56.06} & \colorbox{firstplace}{37.67} & \colorbox{firstplace}{50.98} \\
\bottomrule
\end{tabular}
\end{table*}

Following MVSFormer++~\cite{cao2024mvsformerpp}, we fine-tune the DTU-trained model on BlendedMVS~\cite{yao2020blendedmvs}.
We use dynamic consistency checking~\cite{yan2020dense} to filter and fuse the predicted depth maps.

We evaluate generalization on the eight Intermediate and six Advanced scenes using the official F-score (\cref{tab:tanks}). \method{} achieves the highest mean F-score among the compared methods on both sets, at 69.47 and 45.03, respectively. Compared with MVSFormer++, the gains are 2.29 and 3.43 points, corresponding to relative improvements of 3.4\% and 8.2\%.
Improvements over the backbone occur in 13 of the 14 scenes, including all six Advanced scenes.
On Advanced, gains over SPE-MVS span all six scenes, with the largest in Auditorium (+0.67) and Palace (+0.44).

\begin{figure*}[t]
\centering
\includegraphics[width=0.93\linewidth]{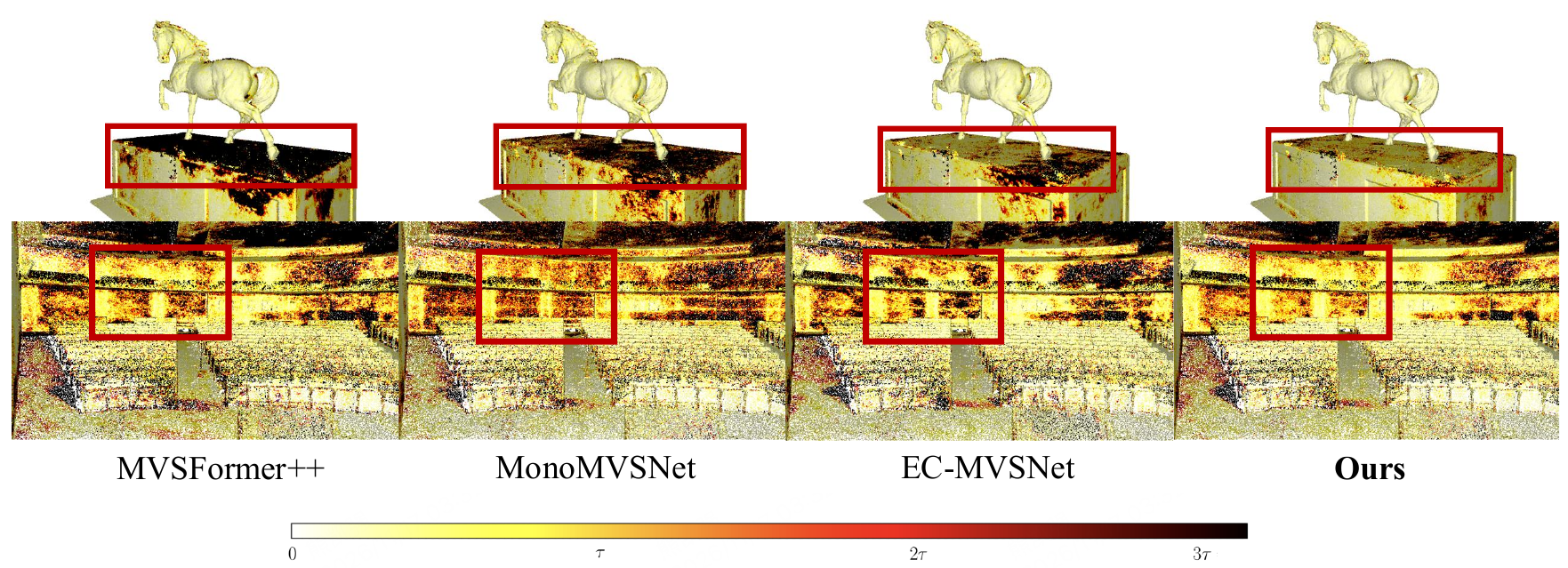}
\caption{\textbf{Point-cloud distance comparison on Tanks\&Temples~\cite{knapitsch2017tanks}.} Lighter colors indicate smaller distances relative to evaluation tolerance $\tau$. Marked regions show weakly textured and reflective surfaces and thin structures.}
\label{fig:tanks_pc}
\end{figure*}

\Cref{fig:tanks_pc} compares point-cloud distance visualizations for MVSFormer++, MonoMVSNet, EC-MVSNet, and \method{}. Colors encode distances relative to the benchmark tolerance $\tau$, from white at zero to black at $3\tau$. In the marked weakly textured and reflective surfaces and thin structures, \method{} yields fewer large-distance regions.

\subsection{Ablation Study}
\label{sec:ablation}
\providecommand{\ablblank}{\underline{\phantom{0.000}}}
\begin{table}[t]
\centering
\caption{{\bf Module and prior ablations on DTU~\cite{aanaes2016large}} (mm). Ray: ray-distance sweeping (otherwise camera-Z). Mono: normalized UniK3D input. Prior pairs share a checkpoint and toggle only \lgdt{}. Results average three runs, except published MVSFormer++~\cite{cao2024mvsformerpp}.}
\label{tab:modules}
\small
\setlength{\tabcolsep}{1.4pt}
\begin{tabular*}{\columnwidth}{@{}l@{\extracolsep{\fill}}cccccc@{}}
\toprule
Variant & \gcfe & \cgg & \lgdt & Acc.$\downarrow$ & Comp.$\downarrow$ & Overall$\downarrow$\\
\midrule
MVSFormer++ & \no & \no & \no & 0.309 & 0.252 & 0.281 \\
+ Ray & \no & \no & \no & 0.309 & 0.252 & 0.281 \\
+ Ray + Mono & \no & \no & \no & 0.308 & 0.252 & 0.280 \\
\midrule
\multicolumn{7}{l}{\textit{Single modules on Ray + Mono}}\\
+ \lgdt{} only & \no & \no & \yes & 0.308 & 0.240 & 0.274\\
+ \gcfe{} only & \yes & \no & \no & 0.309 & 0.245 & 0.277 \\
+ \cgg{} only & \no & \yes & \no & 0.300 & 0.256 & 0.278 \\
\midrule
\multicolumn{7}{l}{\textit{Full-model variants}}\\
w/o \gcfe{} & \no & \yes & \yes & 0.310 & \textbf{0.236} & 0.273\\
w/o \cgg{} & \yes & \no & \yes & 0.307 & 0.239 & 0.273\\
Camera-Z (no Ray) & \yes & \yes & \yes & \textbf{0.296} & 0.244 & \textbf{0.270}\\
\midrule
\multicolumn{7}{l}{\textit{Paired \lgdt{} tests by prior}}\\
DA2 w/o \lgdt{} & \yes & \yes & \no & 0.312 & 0.244 & 0.278 \\
UniK3D w/o \lgdt{} & \yes & \yes & \no & 0.310 & 0.244 & 0.277\\
\addlinespace[1.5pt]
DA2 full & \yes & \yes & \yes & 0.298 & 0.244 & 0.271 \\
\textbf{\method{}} & \yes & \yes & \yes & \textbf{0.296} & 0.244 & \textbf{0.270}\\
\bottomrule
\end{tabular*}
\end{table}

\paragraph{Module contributions.}
\Cref{tab:modules} evaluates single-module and module-removal variants with the same candidate counts, training schedule, and fusion settings.
The input-only control (+\,Ray\,+\,Mono) gives 0.280\,mm Overall, compared with 0.281\,mm for +\,Ray.
In the single-module block, \lgdt{} reaches 0.274\,mm on the same monocular input, while \gcfe{} and \cgg{} reach 0.277 and 0.278\,mm.
Thus, \lgdt{} gives the largest single-module Overall improvement, separating its contribution from the input-only change.

The module-removal rows fix the monocular inputs and test each module within the full system.
With \gcfe{} and \cgg{} fixed, enabling \lgdt{} reduces Overall error from 0.277 to 0.270\,mm and accuracy error from 0.310 to 0.296\,mm, with completeness unchanged at 0.244\,mm.
Removing either supporting module gives 0.273\,mm Overall, showing that feature and cross-view guidance further strengthen the transported evidence.

\paragraph{Ray versus camera-Z sweeping.}
With all modules enabled, camera-Z and ray-distance sweeping both report 0.296/0.244/0.270\,mm at the three-decimal precision of \cref{tab:modules}.
The camera-Z variant changes only the candidate parameterization and corresponding monocular relations.

\begin{figure*}[t]
  \centering
  \includegraphics[width=0.9\linewidth]{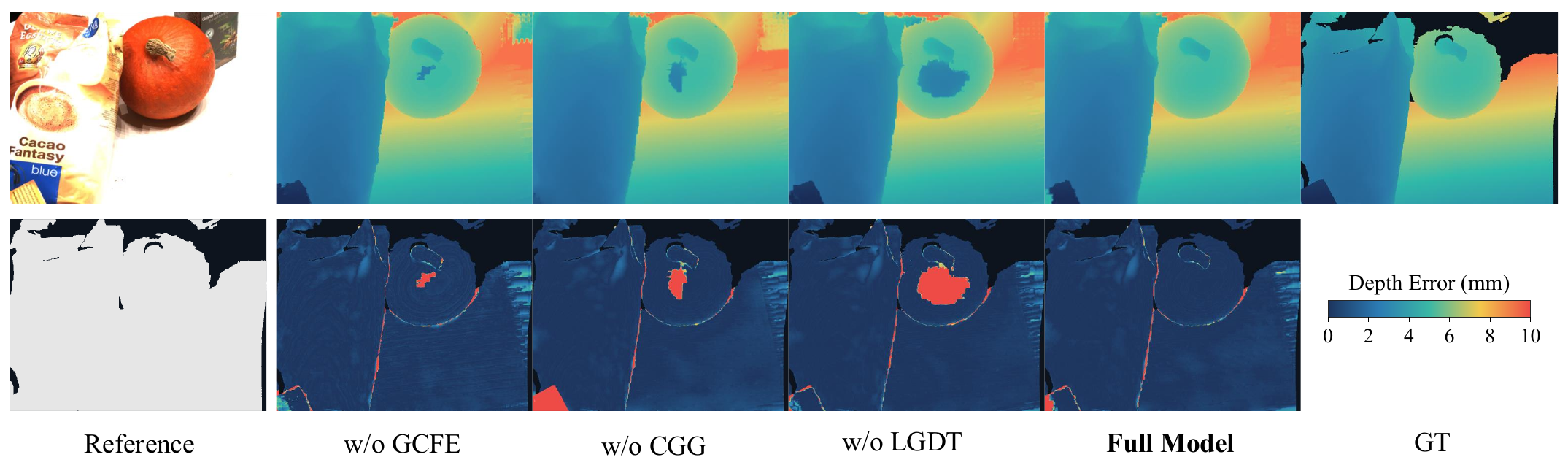}
  \caption{\textbf{Module ablations on a weakly textured, specular DTU~\cite{aanaes2016large} surface.} Top: reference image, predicted depths, and GT. Bottom: GT validity mask (left) and corresponding depth-error maps. Errors share a 0--10\,mm scale; warmer colors indicate larger errors.}
  \label{fig:ablation_depth}
\end{figure*}
\Cref{fig:ablation_depth} illustrates these effects on a weakly textured and specular DTU surface.
Without \lgdt{}, the rounded object contains a large region of incorrect depth, and removing \gcfe{} or \cgg{} also leaves localized errors on its surface.
The full model more closely follows the GT surface and reduces these errors, illustrating where the aggregate gains appear in this example.

\providecommand{\ablblank}{\underline{\phantom{0.000}}}
\begin{table}[t]
\centering
\caption{{\bf LGDT operator ablations on DTU~\cite{aanaes2016large}} (mm), averaged over three training runs. \gcfe{}, \cgg{}, monocular inputs, and training and fusion settings are fixed.}
\label{tab:lgdt_operators}
\small
\setlength{\tabcolsep}{1.4pt}
\begin{tabular*}{\columnwidth}{@{}l@{\extracolsep{\fill}}ccc@{}}
\toprule
Transport operator & Acc.$\downarrow$ & Comp.$\downarrow$ & Overall$\downarrow$\\
\midrule
No transport & 0.310  & 0.244 & 0.277\\
No geometric mapping & 0.310 & 0.240 & 0.275\\
Mapped point sampling & 0.310 & \textbf{0.236} & 0.273\\
Fixed monocular mapping ($\beta=1$) & 0.310 & \textbf{0.236} & 0.273\\
\midrule
\textbf{\lgdt{}} (interval integration) & \textbf{0.296} & 0.244 & \textbf{0.270}\\
\bottomrule
\end{tabular*}
\end{table}

\paragraph{Distribution transport.}
\Cref{tab:lgdt_operators} tests the mapping and integration choices with \gcfe{}, \cgg{}, monocular inputs, and training and fusion settings fixed.
No geometric mapping sets $\alpha_{pq}=1$.
Mapped point sampling retains the learned mapping but approximates each transferred mass by the neighbor density at the mapped target-bin center times the mapped bin width.
Fixed monocular mapping sets $\beta_{pq}=1$ while retaining interval integration, neighbor scoring, overlap handling, and the update gate.

Unmapped transport reaches 0.275\,mm Overall, versus 0.277\,mm without transport.
Fixed mapping and mapped center sampling each give 0.273\,mm, while learned mapping with interval integration reaches 0.270\,mm.
These two comparisons isolate distinct effects: adapting the depth correspondence and allocating probability over finite intervals.
Each reduces mean Overall error by 0.003\,mm and accuracy error by 0.014\,mm relative to its respective control.
In \cref{fig:lgdt_mechanism}, the mapped neighbor peak adds probability near the GT depth.

\paragraph{Monocular geometry for hypothesis mapping.}
\Cref{fig:overview_results}(b) measures mean absolute log-depth-ratio error $|\Delta_{\rm mono}-\Delta_{\rm GT}|$ on identical DTU pairs without confidence filtering or GT alignment; DA2 inverse depth is inverted.
From 8 to 512 input pixels, UniK3D error grows from 0.00332 to 0.04080 and DA2 error from 0.01627 to 0.36502.
These ratio statistics motivate local mapping; its reconstruction benefit is measured by the paired prior tests below.

\paragraph{Monocular prior replacement.}
For each prior, paired rows in \cref{tab:modules} toggle only \lgdt{} in the same full-model checkpoint, keeping \gcfe{}, \cgg{}, and fusion fixed.
Overall falls from 0.278 to 0.271\,mm with DA2 and from 0.277 to 0.270\,mm with UniK3D.
Both pairs improve accuracy by 0.014\,mm with completeness unchanged, showing a transport benefit under either prior.

\subsection{Efficiency}
\label{sec:efficiency}
\providecommand{\ablblank}{\underline{\phantom{0.000}}}
\begin{table}[t]
\centering
\caption{\textbf{Inference cost on DTU.} Five $1152\times1536$ views, batch size one, FP32 on an H100; means over 30 repetitions. Times are in seconds; Total is MVS + Mono., excluding fusion. Mono. uses one view for MonoMVSNet/EC-MVSNet and five for ours. Params.: trainable/total (M), including frozen models. Mem.: peak MVS allocation (GiB) with cached priors, excluding the predictor. Buffer release is a memory-only baseline control with unchanged predictions.}
\label{tab:efficiency}
\small
\renewcommand{\arraystretch}{1.15}
\setlength{\tabcolsep}{1.4pt}
\begin{tabular*}{\columnwidth}{@{}l@{\extracolsep{\fill}}ccccc@{}}
\toprule
Method & Params. & MVS & Mono. & Total & Mem.\\
\midrule
MVSFormer++~\cite{cao2024mvsformerpp} & 39.47/126.05 & 0.497 & -- & 0.497 & 3.47\\
\quad + buffer release & -- & -- & -- & -- & \textbf{2.74}\\
MonoMVSNet~\cite{monomvs2025} & 2.89/\textbf{27.68} & \textbf{0.211} & 0.064 & \textbf{0.275} & 2.92\\
EC-MVSNet~\cite{wang2026ecmvsnet} & \textbf{2.85}/100.32 & 0.547 & \textbf{0.025} & 0.572 & 3.36\\
\midrule
Without \lgdt{} & 39.48/243.30 & 0.644 & 0.087 & 0.731 & 2.88\\
\textbf{\method{}} & 39.49/243.30 & 0.707 & 0.087 & 0.794 & 2.88\\
\bottomrule
\end{tabular*}
\end{table}

We use CUDA synchronization, 10 warmups, and 30 repetitions (\cref{tab:efficiency}).
The full system takes 0.794\,s before fusion: 0.707\,s for MVS and 0.087\,s for five-view monocular prediction.
Disabling only \lgdt{} in the full checkpoint saves 0.063\,s.
The modules add about 11K trainable parameters (435 for \lgdt{}); the 243.30M total includes frozen UniK3D.
With the same buffer-release policy, peak MVS memory is 2.74\,GiB for the backbone and 2.88\,GiB for our variants.
Buffer release lowers the original backbone's 3.47\,GiB peak without changing predictions.
Cached priors avoid repeated monocular inference for reused images.
Future acceleration can target fused CDF queries and neighborhood reductions.

\paragraph{Limitations.}
The bounded, sign-preserving mapping cannot reverse an incorrect monocular ordering.
Incorrect local geometry can map a neighbor peak into the wrong target bin despite valid support overlap.
Overlap checks range compatibility; predicted errors and gating control contributions without guaranteeing rejection.
One four-neighbor update per stage also limits spatial reach.

\section{Conclusion}
\label{sec:conclusion}
We presented \method{} to share metric matching evidence through local monocular geometry.
Its core, \lgdt{}, learns correspondences between neighboring candidate grids and divides probability mass among overlapping target intervals.
This separates the geometric placement of evidence from its multi-view metric support, with weights and a gate controlling the update.
\gcfe{} and \cgg{} strengthen the evidence through geometry-conditioned features and cross-view guidance.
Controlled ablations support both learned correspondence and interval integration; paired tests with UniK3D and DA2 each reduce DTU Overall error by 0.007\,mm when \lgdt{} is enabled.
The full method achieves 0.270\,mm DTU Overall and Tanks\&Temples F-scores of 69.47 Intermediate and 45.03 Advanced.

\FloatBarrier

{\small
\bibliographystyle{lgmvsnet_citeorder}
\bibliography{references}
}
\end{document}